\pdfoutput=1
\documentclass[10pt, a4paper]{dukenlp}
\usepackage{natbib}
\renewcommand{\cite}{\citep} %
\usepackage{times}
\usepackage{latexsym}
\usepackage[T1]{fontenc}
\usepackage[utf8]{inputenc}
\usepackage{microtype}
\usepackage{inconsolata}
\usepackage{graphicx}
\usepackage{xcolor}
\usepackage{booktabs}
\usepackage{placeins}
\usepackage{wrapfig}
\usepackage{newunicodechar}

\title{VaxCC: Mapping the Evolution of Vaccine Discourse at Internet Scale}
\author{Sanxing Chen$^1$, Zini Yang$^1$, Ilse Campos$^2$, Yukun Huang$^1$, Jun Yang$^1$, Lavanya Vasudevan$^2$, Bhuwan Dhingra$^1$ \\
  $^1$Department of Computer Science, Duke University \\
  $^2$Hubert Department of Global Health, Rollins School of Public Health, Emory University \\
  \texttt{sanxing.chen@duke.edu, bdhingra@cs.duke.edu}}

\begin{document}
\maketitle

\begin{abstract}
Monitoring vaccine discourse at internet scale could help detect emerging narratives and understand shifts in vaccine concerns to inform public health communication.
Online vaccine concerns may emerge across many websites and change in wording and framing over time, making it difficult to study at web scale and trace back to supporting evidence.
We present VaxCC, a system that utilizes both the representation and reasoning capabilities of LLMs to extract vaccine topics from Common Crawl.
From 20B web pages, we obtain 3.9M unique pages containing vaccine concerns in 148 languages and 50.6K topic groups spanning January 2018 through September 2026. 
We design an interactive dashboard where the users can examine the evolution of topics across time grouped using a validated taxonomy, and zoom in from broad patterns to individual records linked to their original pages.
VaxCC quantifies how the global vaccine discourse has evolved over the past few years, with distinct trends visible in different concern families.
We evaluate the quality of the labels produced by the system and demonstrate its effectiveness in both identifying emergent dialogue and retrospectively tracking narrative evolution with case studies, such as a new topic on the H3N2 subclade K flu variant appearing in December 2025.
A demo is available at \url{https://nlplab.cs.duke.edu/vaxcc/}.
\end{abstract}
\makeatletter\global\@topnum\z@\makeatother %
\setcounter{topnumber}{1} %

\begin{table*}[t]
\centering
\small
\begin{tabular*}{\textwidth}{@{\extracolsep{\fill}}lllll@{}}
\toprule
Work & Sources & Period & Labels & Topics \\
\midrule
VCP, Larson et al.\ \citeyearpar{larson2013measuring} & online media & 2011--12 & manual & no \\
EARS, White et al.\ \citeyearpar{white2023ears} & social media, forum & 2020--22 & taxonomy & no \\
CoVaxxy, DeVerna et al.\ \citeyearpar{deverna2021covaxxy} & tweets & 2021 & source credibility & no \\
VaccinItaly, Pierri et al.\ \citeyearpar{pierri2021vaccinitaly} & tweets, Facebook & 2020--21 & source credibility & no \\
Huang et al.\ \citeyearpar{huang2024nlp} & social media & 2011--21 & sentiment, vaccine hesitancy (3Cs) & no \\
Gyawali et al.\ \citeyearpar{gyawali2025shifting} & tweets & 2013--22 & stance & no \\
Lindelof et al.\ \citeyearpar{lindelof2023dynamics} & tweets & 2020--21 & negative stance & yes \\
VaxCC & Common Crawl (open web) & 2018--26 & VaxConcerns, stance & yes \\
\bottomrule
\end{tabular*}
\caption{Comparison with prior vaccine and public-health monitoring work. Topics: whether topics are discovered automatically. VaxCC is a \emph{living} system that continues to process new monthly releases from Common Crawl.
}
\label{tab:comparison}
\end{table*}

\section{Introduction}

\begin{wrapfigure}{r}{0.45\textwidth}
\centering
\vspace{-\baselineskip}
\includegraphics[width=\linewidth]{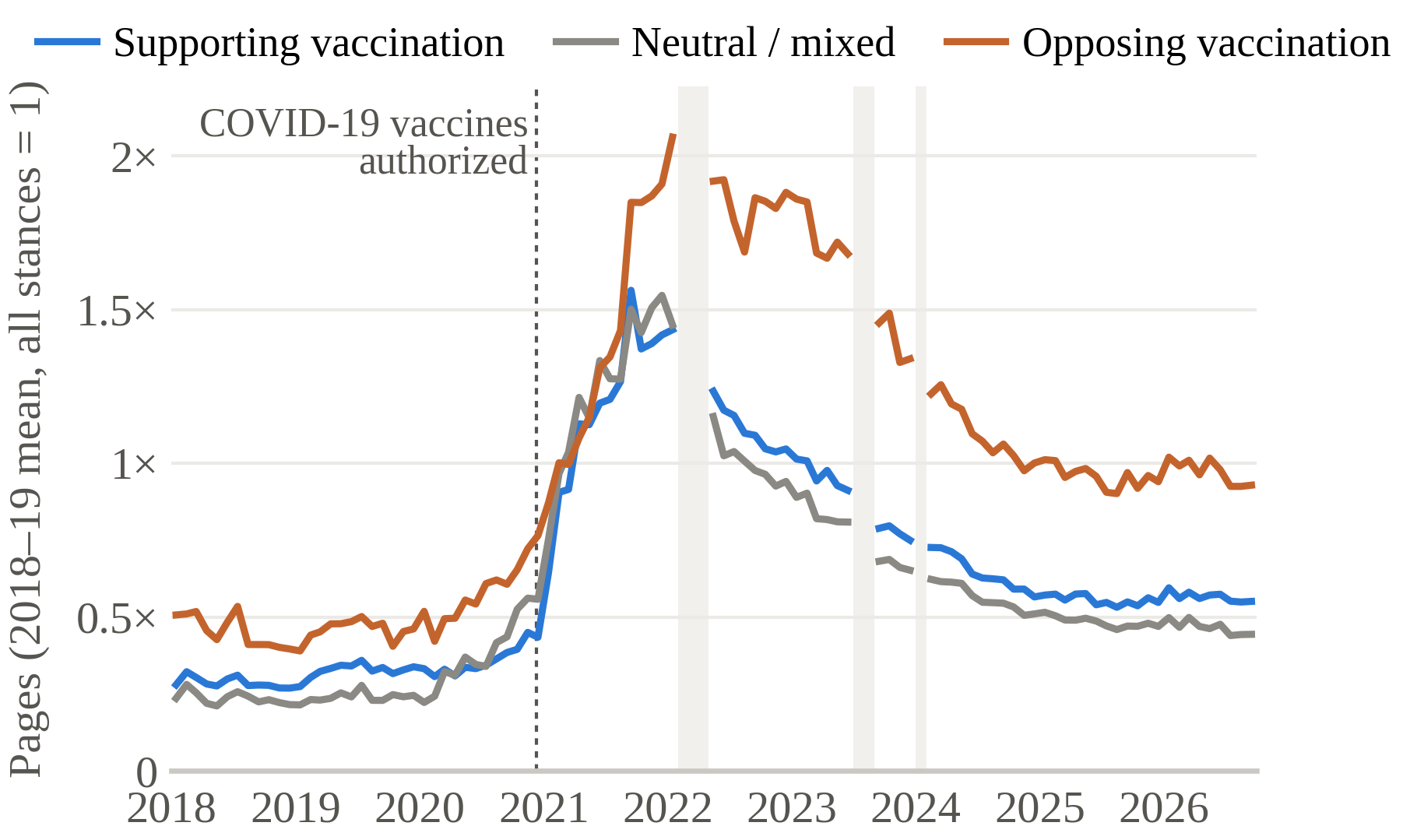}
\caption{Monthly online vaccine sources by stance, shown relative to the 2018--19 monthly mean of all pages. Time periods without Common Crawl releases are shaded. The dashed line marks the first time the Pfizer-BioNTech COVID-19 Vaccine was available under EUA (December 2020) in the United States.}
\label{fig:monthly-activity}
\end{wrapfigure}
Vaccines are fundamental public health interventions and are widely discussed online with a range of views spanning the spectrum of acceptance to opposition. On the internet, vaccine topics may appear across scattered websites, change in framing or phrasing, and be repeated, supported or refuted by different sources. A single webpage therefore cannot show when a narrative becomes visible, how it evolves, or which pages support an observed pattern.
We present VaxCC, a system that analyzes the largest publicly available web crawl dataset Common Crawl to organize online sources that discuss vaccine concerns and discover patterns in vaccine topics over time.

Past efforts to surface online vaccine discourse have been limited by the scope of their analysis.
For example, \citet{stureborg2024vaxconcerns} analyze content from nine hand-picked anti-vaccination websites.
Other studies have analyzed individual social-media platforms \cite{li2023classifying,kunneman2020monitoring,lindelof2023dynamics,deverna2021covaxxy,pierri2021vaccinitaly,bonnevie2021quantifying}, or curated news collections~\cite{larson2013measuring,roberts2021mediacloud}. These studies touch on narratives circulating on particular platforms, but provide very limited coverage of the broader internet.
In contrast, VaxCC processes 20 billion web pages sampled from Common Crawl, which accounts for roughly 10\% of this largest open web crawl dataset between January 2018 and September 2026.
Different from prior studies that track a selected set of concerns pre-defined by the investigators, VaxCC is capable of surfacing novel narratives in a platform and website agnostic approach.
Compared with existing vaccine and public-health monitoring work (\autoref{tab:comparison}), VaxCC presents the broadest coverage of open web archives together with automatically discovered topics.
The system covers online sources irrespective of their stances (positive/neutral/negative) toward vaccine, and it does not verify their content from a factuality standpoint.

\begin{figure*}[t]
\centering
\includegraphics[width=\textwidth]{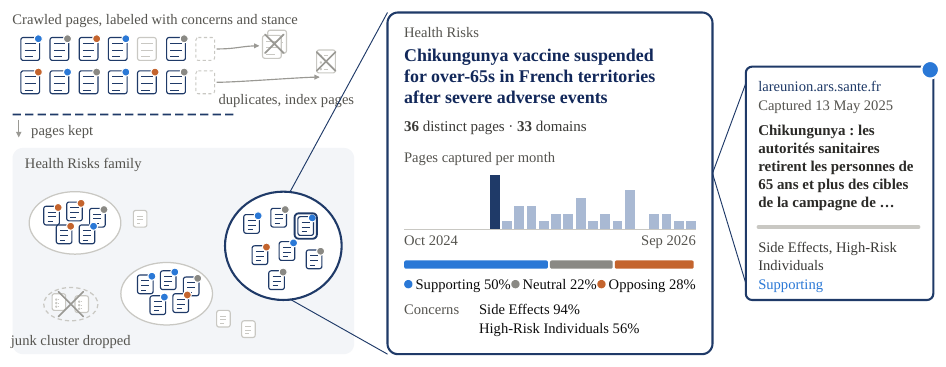}
\caption{Overview of the VaxCC pipeline and outcome. After filtering and labeling, crawled pages are clustered by embedding similarity of page text within each concern family. An LLM reviews each cluster, drops low-quality ones, and generates a title for the rest. A cluster represents a coherent topic group, where we can observe trends of activity through time. An example is shown in the middle with stored original excerpt (right).}
\label{fig:system-pipeline}
\end{figure*}

The analytical capability of VaxCC is driven by recent advances in large language models (LLMs).
In VaxCC, an LLM classifier filters noisy web corpus and sorts relevant pages into 5 concern families and 19 fine-grained categories based on the validated VaxConcerns taxonomy~\cite{stureborg2024vaxconcerns}---the LLM-based approach for filtering and sorting has been shown to be more effective than expensive crowd-sourcing~\cite{zhu2024hierarchical}. 
Topic modeling techniques have long been adopted to surface themes in health discourse without predefined labels~\cite{surian2016characterizing,lindelof2023dynamics}, and to track emerging stories~\cite{hanley2024specious}.
LLM-based text embeddings now provide greater representational expressiveness to topic modeling approaches~\cite{grootendorst2022bertopic}, which we utilize to cluster semantically similar online sources into specific topic groups. The interactive web interface shows the evolution of vaccine discourse on a crawl-time timeline, alongside LLM summaries of the otherwise lengthy documents. \autoref{fig:monthly-activity} shows the aggregated activity of vaccine discourse surfaced by our system.

VaxCC makes three contributions. First, it introduces a scalable pipeline that streams 20B Common Crawl pages and obtains 3.9M multilingual vaccine-concern documents from more than 550K websites, organized into 51K high-quality topic groups. Second, it enables internet-scale analysis of vaccine discourse, revealing interesting observation of activities, including how narratives shifted through the COVID-19 pandemic. Third, VaxCC surfaces new narratives with helpful labels such as concern categories, stance and LLM summary. Its multilevel interactive website allows users to compare patterns across time, sources, countries, and more for in-depth analysis.
A key proposed application of VaxCC is for public-health researchers to examine and respond to vaccine narratives and vaccine discourse patterns through time. 

\section{Data \& System Pipeline}
\label{sec:pipeline}

VaxCC finds vaccine discourse from raw web pages and maps it to topic groups with activity over time. Figure~\ref{fig:system-pipeline} illustrates our pipeline which we will introduce in detail in the rest of this section.

\begin{figure*}[t]
\centering
\includegraphics[width=\textwidth]{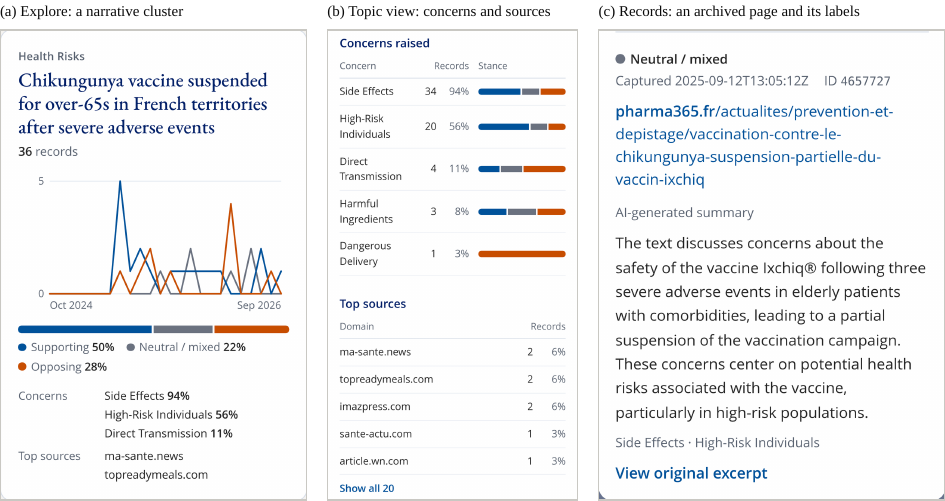}
\caption{Three views of the VaxCC interface. (a) Explore shows the cluster's family, generated title, size, monthly activity by stance, stance composition, concerns, and top sources. (b) Opening the card shows each concern's stance mix and the cluster's sources. (c) Each record links to its original page and shows its AI-generated summary, concern and stance labels, and expands to the crawled excerpt.}
\label{fig:interface}
\end{figure*}
\setcounter{topnumber}{2} %

\subsection{Web Collection and Retrieval}

Common Crawl provides crawled snapshots of the open web usually on a monthly basis. VaxCC streams roughly 10\% of released pages captured between January 2018 and September 2026, which account for more than 20B page records. For each page, we extract the main text and apply a multilingual vaccine-keyword filter, which keeps about 1 in 500 pages. We retain the record identifier, source URL, crawl timestamp,\footnote{The timestamp records when Common Crawl captured a page, rather than necessarily when the page was published or first appeared online. VaxCC therefore reports the earliest observed capture in our sample, not the origin of a narrative.} language metadata, and available text for downstream analysis and source inspection. 

\subsection{Concern and Stance Annotation}

After keyword filtering, the candidate sources still include many pages irrelevant to vaccine concerns.
Therefore, we prompt an efficient open-weight LLM (Qwen3.5-4B) to identify substantive discussion of vaccine topics, assign one or more of the 19 categories defined by the VaxConcerns taxonomy \cite{stureborg2024vaxconcerns}, and generate a concern-focused summary.
After removing exact duplicates, this process keeps 3.9M unique pages pertaining to vaccine topics.
On a set of 200 expert-annotated pages, the classifier achieves a micro-F1 of 72.5\% in sorting pages into the 5 concern families (shown as row headings in \autoref{tab:family-periods}), and a micro-F1 of 52.1\% for the 19 fine-grained categories. We focus on findings at the family level for better accuracy.
The same model also labels each page as \emph{vaccine-supporting}, \emph{vaccine-opposing}, or \emph{neutral/mixed} toward vaccine for analytic purposes.

\subsection{Topic Groups and Trends}

While the concern categories are predefined using the VaxConcerns taxonomy to cover broad issues, subsequent topic modeling techniques are required to find fine-grained topic groups.
We cluster pages within each of the five top-level VaxConcerns families.
We employ EmbeddingGemma to embed the first 1,000 characters of each page, reduce the embeddings with UMAP, and cluster pages with HDBSCAN~\cite{malzer2020hybrid}.
The minimal size of a cluster is set to 8 documents.
Finally, we use Qwen3.8-27B to review three central and up to nine randomly sampled members of each cluster.
It excludes clusters that consist mostly of off-topic or junk posts, and generates a coherent topic title for the remaining, yielding 50.6K narrative groups.
Compared with the previous page-level LLM filtration, this larger reasoning model is stricter and more sophisticated in its decisions, acting as the final layer of quality control.
We use Common Crawl's capture dates to track narratives over time.

\begin{table}[t]
\centering
\small
\setlength{\tabcolsep}{2.0pt}
\begin{tabular}{@{}lrrrrr@{}}
\toprule
 & \multicolumn{3}{c}{Per 1M pages} & \multicolumn{2}{c}{Ratio to 18--19} \\
\cmidrule(lr){2-4}\cmidrule(lr){5-6}
Family & 18--19 & 21--23 & 24--26 & During & After \\
\midrule
Issues with Research & 15 & 47 & 28 & 3.0 & 1.81 \\
Lack of Benefits & 26 & 88 & 50 & 3.5 & 1.96 \\
Health Risks & 40 & 123 & 76 & 3.1 & 1.90 \\
Individual Rights & 11 & 63 & 33 & \textbf{5.9} & \textbf{3.16} \\
Untrustworthy Actors & 36 & 141 & 89 & \textbf{4.0} & \textbf{2.49} \\
\midrule
All concerns & 127 & 462 & 277 & 3.6 & 2.17 \\
\bottomrule
\end{tabular}
\caption{Concern family labels per million pages processed in each VaxConcerns family before (2018--2019), during (2021--2023), and after (2024--2026) the pandemic, with ratios to the pre-pandemic level. Bold ratios exceed the all-concerns ratio.}
\label{tab:family-periods}
\end{table}

\section{Interface}
\label{sec:interface}

We design a user-friendly interface to access the data produced by VaxCC.
The \emph{Overview} shows activity over crawl time and compares concern families across vaccine stances. It provides summary statistics regarding common vaccine types, mentioned locations, and frequent source domains. This view gives an overview and helps to locate a pattern worth investigating.

Serving the central outcome of VaxCC is the \emph{Topic Explorer}, which links different views of each topic group (\autoref{fig:interface}).
Entering the interface, users see at first glance topic groups that gained traction in recent months, and can search and filter by concern family.
Each group includes a monthly activity curve, a readable title summarizing the topic and associated narratives. Expanding the topic view, users can see activities broken down in different taxonomic categories, topic keywords, language coverage, and top domains. This view gives users a high-level understanding of the recurring narrative.
If interested, users can further open a record in the group to read its full raw content and trace the provenance of specific claims.
There is a \emph{Records} page to give browse and search access to all 3.9M records including those outside any cluster.

A user often starts by searching or browsing over the \emph{Topic Explorer}. Following the example in \autoref{fig:interface}, the overview of topic card shows a mixed feeling toward the Chikungunya vaccine suspension in French territories. The topic peaks in May 2025, after online reports that health authorities withdrew people aged 65 and over from the vaccination campaign in La Réunion and Mayotte. Opening the detailed topic view shows stance break-downs of top concern categories. Users can further read the LLM summary of each record or check their stored excerpt.

\begin{figure}[!t]
\centering
\includegraphics[width=0.5\linewidth]{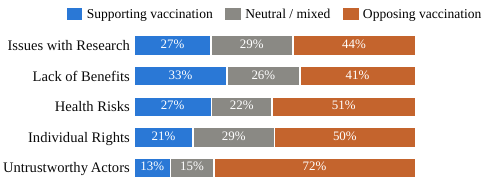}
\caption{Stance of pages labeled with each concern family. See appendix for the per-category breakdown.}
\label{fig:category-stance}
\end{figure}

\section{Findings from VaxCC Data}

The information landscape of vaccine concerns changed drastically through the COVID-19 pandemic. We show an overview of the trend of discussion density in \autoref{fig:monthly-activity}. In this section, we go through more in-depth findings from data curated by VaxCC.

We first examine the numbers of pages labeled using the VaxConcerns taxonomy. \autoref{tab:family-periods} shows that Lack of Benefits, Health Risks, and Untrustworthy Actors are the top three concern families.
The average growth rate of all concern families is at 3.6x during the pandemic with Individual Rights and Untrustworthy Actors being the two families that grew faster. 
After the pandemic, all families stay above their pre-pandemic levels, and these two are further above.

We find that the stance toward vaccination is distributed very differently across concern families. For example, documents citing untrustworthy actors are much more likely to take an opposing stance. Pages discussing the lack of benefits have the largest supporting share despite the concern (\autoref{fig:category-stance}).
Interestingly, we find source concentration differs across stance groups. Although each stance group spans a large number of websites, vaccine-opposing pages are more concentrated. We count the 100 most frequent hostnames for each of the three stances. The vaccine-opposing set accounts for 15.0\% of unique pages, compared with 6.9\% of the neutral/mixed and 5.3\% of the vaccine-supporting set. There are in total 182K, 282K, and 284K hostnames covered content of the three stances respectively.

\begin{figure}[t]
\centering
\begin{minipage}[t]{0.43\linewidth}
\vspace{0pt}
\centering
\includegraphics[width=\linewidth]{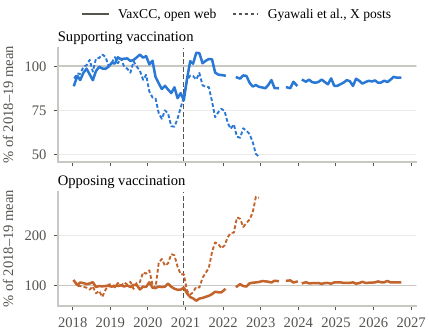}
\caption{Share of pages (VaxCC) and of X posts \cite{gyawali2025shifting} supporting and opposing vaccines, each relative to its 2018--19 mean. The X curves are digitized from the published figure. December 2020 (dashed line) marks first COVID-19 vaccine EUA.}
\label{fig:stance-vs-x}
\end{minipage}\hfill
\begin{minipage}[t]{0.54\linewidth}
\vspace{0pt}
\centering
\includegraphics[width=\linewidth]{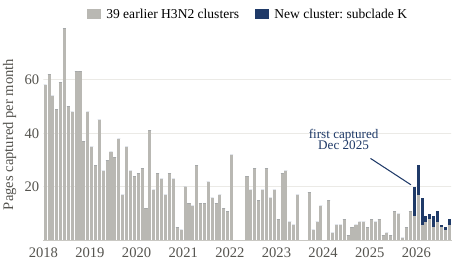}
\caption{Combined pages captured per month in all VaxCC narrative groups that concern the seasonal H3N2 flu strain. The navy bar area shows the emergence of a new topic group on the H3N2 subclade K variant.}
\label{fig:case-subk}
\end{minipage}
\end{figure}

Comparing the VaxCC stance mix with an independent study of 18 million X (formerly Twitter) posts~\cite{gyawali2025shifting}, we see the two agree largely in changes of direction during the pandemic but depart afterward (\autoref{fig:stance-vs-x}).
Relative to 2018-2019, in both sources the supporting share falls during 2020 and recovers in early 2021, in tandem with the share of people's willingness to get vaccinated in a nationally representative survey of US adults~\cite{funk2021growing}.

The supporting share falls again in the second half of 2021 when vaccination mandates were introduced and Individual Rights concerns grew most (\autoref{tab:family-periods}). The trends from the two studies finally diverge: stance shares on the open web eventually return to the same level as before the pandemic, while X posts continue to lean more negative.
We observe a lag of roughly two months of VaxCC's capture time compared to actual post timestamp from social media due to the unavoidable time gap between publication and Common Crawl indexing.

\autoref{fig:case-subk} shows a case study of a new topic group of a long-standing concern discovered by VaxCC.
Each year, we see a recurrent concern that the season's H3N2 vaccine does not cover the circulating strain.
From the 2014-15 strain drift to egg-adaptation mutations, the system discovers 39 clusters through the years.
In late 2025, a new H3N2 variant, subclade K, emerged and drew ``super flu'' headlines due to high case numbers. 
VaxCC forms a new topic group titled ``Concerns that H3N2 Subclade
K flu strain may escape current vaccine protection'' with the first capture in early December 2025.
By September 2026, it has accumulated 48 pages from 46 domains, including US news as well as reports from Germany and Turkey sites.
We verify the cluster can emerge from our pipeline based on the December 2025 data alone---all 14 pages about this topic of that month are clustered in a 15-page group.

VaxCC also preserves a significant portion of multilingual content with 28\% of the total records being non-English. 148 languages are counted and 12 of which have more than 10K records. Overall stances distribution differ significantly across languages. For example, we see 50\% of French pages oppose vaccination, against 8\% of Chinese and 23\% of Spanish pages, in line with country-level vaccine hesitancy reports~\cite{lazarus2022revisiting}.

\begin{table*}[t]
\centering
\small
\begin{tabular}{@{}lrrrrrrrrr@{}}
\toprule
 & \multicolumn{3}{c}{Any concern} & \multicolumn{3}{c}{Family (micro)} & \multicolumn{3}{c}{Category (micro)} \\
\cmidrule(lr){2-4}\cmidrule(lr){5-7}\cmidrule(l){8-10}
Model & P & R & F1 & P & R & F1 & P & R & F1 \\
\midrule
Qwen3.5-4B (ours) & 86.7 & 81.2 & 83.9 & 73.4 & 71.7 & 72.5 & 43.6 & 64.8 & 52.1 \\
\midrule
Qwen3-4B-Instruct-2507 & 78.3 & 86.5 & 82.2 & 56.6 & 70.9 & 62.9 & 36.3 & 50.0 & 42.1 \\
Qwen3.5-9B & \textbf{90.5} & 79.2 & 84.4 & \textbf{80.8} & 63.0 & 70.8 & 53.4 & 51.6 & 52.5 \\
GPT-4o & 82.7 & \textbf{94.8} & \textbf{88.3} & 75.2 & 78.7 & 76.9 & 57.3 & 70.5 & 63.2 \\
GPT-6.2 Astra (low) & 85.1 & 89.6 & 87.3 & 76.6 & \textbf{82.7} & \textbf{79.5} & \textbf{64.6} & \textbf{76.2} & \textbf{69.9} \\
\bottomrule
\end{tabular}
\caption{Concern classification performance at three levels (coarse to fine) on the 200 expert-annotated pages (\%). All models receive the same prompt with JSON schema and return one prediction per page. Bold marks the best value in each metric. We focus on the more reliable concern family level for the main study.}
\label{tab:concern-models}
\end{table*}

\begin{table}[t]
\centering
\small
\setlength{\tabcolsep}{3.5pt}
\begin{tabular}{@{}lcc@{}}
\toprule
Metric & Result & Agreement (\%\,/\,$\kappa$) \\
\midrule
\multicolumn{3}{@{}l}{\textit{Records (n=90)}} \\
Stance accuracy & 74.4 & 91.1 / 0.86 \\
Stance macro-F1 & 74.0 & \\
Summary error-free & 86.0 & 90.5 / 0.60 \\
Summary major error & 6.4 & \\
\midrule
\multicolumn{3}{@{}l}{\textit{Clusters (24 $\times$ 5 members)}} \\
Member matches title & 86.3 & 95.8 / 0.82 \\
Clusters with $\geq$4/5 match & 85.4 & \\
\bottomrule
\end{tabular}
\caption{Human quality audit on VaxCC samples. Results pooled over two independent annotators, and their agreement before any adjudication.}
\label{tab:human-audit}
\end{table}

\section{Evaluation}
\label{sec:evaluation}

We evaluate the quality of key model outputs that VaxCC provides.
Two annotators labeled stances of 90 records, roughly equally distributed among predicted stances, and faithfulness of corresponding LLM-generated summaries.
\autoref{tab:human-audit} shows a pooled accuracy of 74.4\% for the stance classification. LLM's main error is predicting support for vaccination on pages humans consider neutral.
86\% of annotated LLM summaries contain no error.
In the 6.4\% found to have major errors, the LLM hallucinates concerns that are not present in the document, attributes a claim to the wrong source, or reverses the document's stance.
The same annotators also judged 24 narrative clusters each with 5 documents to see if the generated topic title matches each of them. The results show 85.4\% clusters have at most one mismatched member, indicating high coherence.
Annotator agreements are above 90\% for all the tasks.

We also evaluate the LLM concern classifier on a dataset released by \citet{stureborg2024vaxconcerns}.
The dataset consists of 200 passages from online articles with expert annotations on vaccine concerns under the taxonomy.
We compare our chosen Qwen3.5-4B~\cite{qwen3.5} with other model options including two variants from the same Qwen3 family and OpenAI's latest non-reasoning (GPT-4o) and reasoning models (GPT-6.2 Astra).
While Qwen3.5-4B supports reasoning (i.e., leveraging long Chain-of-Thought for prediction), we cannot afford the excessive inference cost under VaxCC's heavy workload.
Therefore, we benchmark all models under non-reasoning mode, except GPT-6.2 Astra where we allow the lowest thinking budget as a note for upper-bound performance.
We find Qwen3.5-4B to be very competitive to the larger 9B variant (\autoref{tab:concern-models}). Proprietary frontier models excel mainly in fine-grained labeling regimes, which could be used to enhance the system when costs go down.

\section{Conclusion}
The VaxCC system tracks vaccine concerns across the open web over time. It combines a validated taxonomy with automatic discovery of emergent narratives to gain quantitative and qualitative understanding of the vaccine discourse. We report many interesting retrospective findings through periods of high activity such as the COVID-19 pandemic.
It validates the usage of state-of-the-art LLMs to mine insights from the open web at the scale of billions of pages.
Similar pipelines can be applied to other health topics and text corpora. 
We hope to inspire future work in aggregating open web information bottom-up to aid public health dialogue and decision-making.

\paragraph{Limitations} VaxCC sources freely accessible public information from Common Crawl, which does not cover most social media websites.
Common Crawl does not provide any indication of information consumption beyond the existence of the web content at the time of crawling.
For example, we cannot assess the influence of a particular narrative among different populations.
The system also lacks accurate geographic tags about the sources beyond inference from top-level domains and languages.
The time considered in the system and used in the temporal analysis indicates the crawl time rather than the actual publication date.

\section*{Ethical Considerations}
VaxCC analyzes publicly accessible pages released by Common Crawl and collects no personal data beyond these.
VaxCC labels concerns and stance, not whether a claim is true. The vaccine discourse it surfaces includes misinformation. Surfacing emerging narratives may still facilitate a timely public health communication response. Since VaxCC also includes expert-derived and scientific vaccine discourse, it may also serve as a resource for crafting a public health communication response to emerging narratives.
Our system does not implement any mechanism that would indicate information consumption or facilitate persuasion.
The system relies on LLMs for labels, which may contain errors as we reported in the evaluation.
The interface marks AI-generated content and provides sources so users can verify it.

\section*{Acknowledgements}
The VaxCC pipeline, website, and analyses were designed by the authors and implemented with the help of Claude Opus 5.5 and Claude Fable 5.2 running in Claude Code.
The analyses were formulated by the authors but carried out by the coding agent, and the results were then manually reviewed.
All figures and tables in the paper were generated by the same coding agent based on instructions and feedback from the authors, and then manually reviewed.
The paper was written by the authors, with iterative feedback and suggested edits from Opus 5.5 that the authors reviewed and applied by hand.
Different from the main text, a first draft of this section was generated by Opus 5.5 and manually edited.
The human evaluation labels in Section 5 were produced by the human annotators with AI assistance in translating non-English sources. 
The authors take responsibility for the final content of this paper, including text, claims, or artifacts produced with the aid of generative AI.

We thank members of the NLP group at Duke University for fruitful discussions.
This work was supported by NSF award IIS-2211526.

\bibliographystyle{acl_natbib}
\bibliography{references}

\clearpage
\newpage

\appendix
\section{Common Crawl Streaming Details}
We want to ensure similar amount of data processed in a monthly basis so we can analyze temporal trend.
We do so by controlling the amount of pages processed in our pipeline.
Specifically, Common Crawl uses the WARC format to store the raw captures, each WARC file has a 1GB target size following conventions.
VaxCC aims to process 9K WARC files per monthly release, which takes about 30 GPU-hours per monthly release on a single Nvidia RTX Pro 6000.
Earlier Common Crawl releases were sometimes in bi-monthly frequency. We adjust accordingly.
As pages per file vary, we report rates per million pages processed.

\section{Concern Categories}
\label{app:stance}

\begin{figure}[h]
\centering
\begin{minipage}[t]{0.48\linewidth}
\vspace{0pt}
\centering
\includegraphics[width=\linewidth]{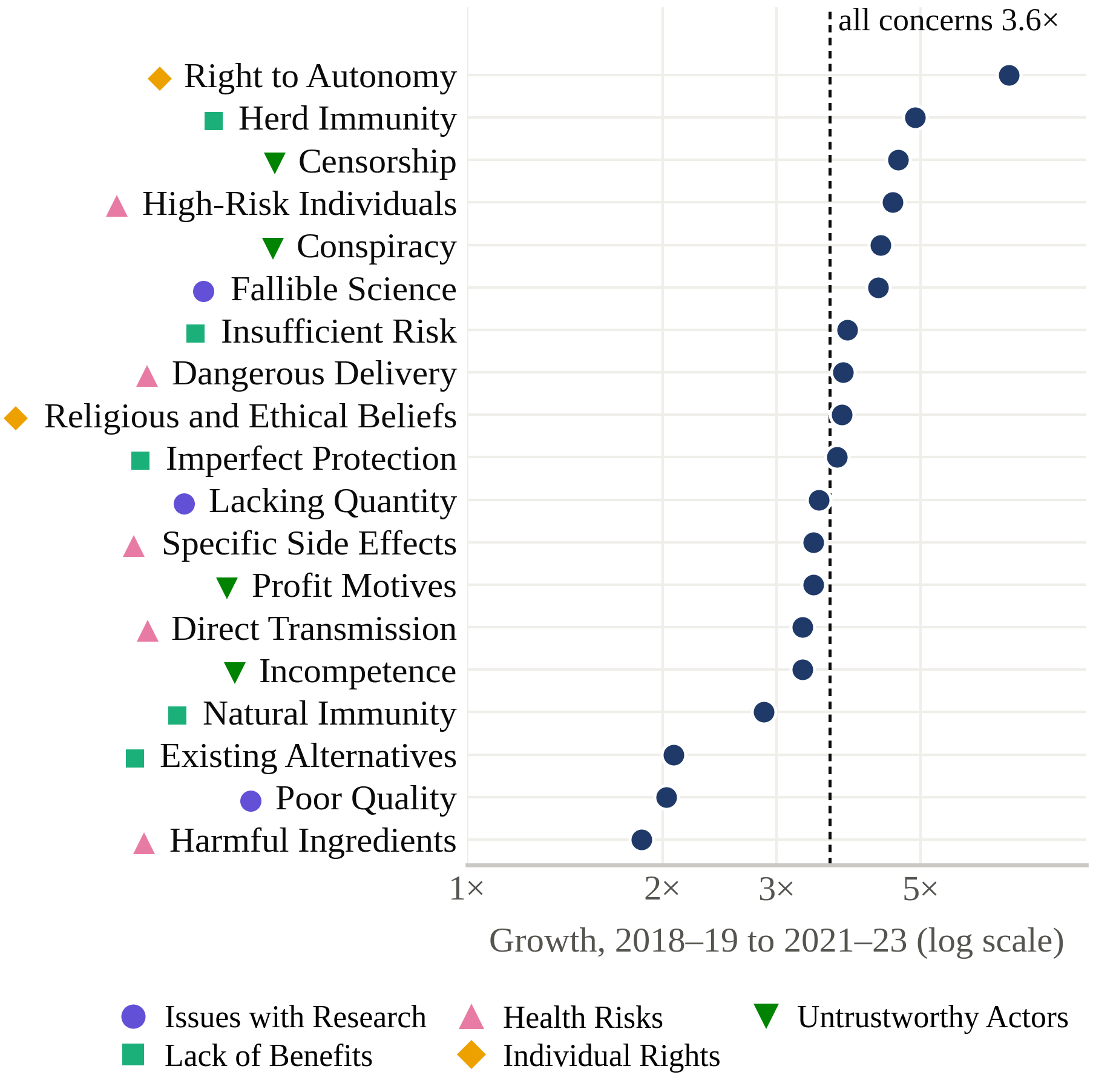}
\caption{Growth of each secondary concern category from 2018--2019 to 2021--2023.}
\label{fig:category-shift}
\end{minipage}\hfill
\begin{minipage}[t]{0.48\linewidth}
\vspace{0pt}
\centering
\includegraphics[width=\linewidth]{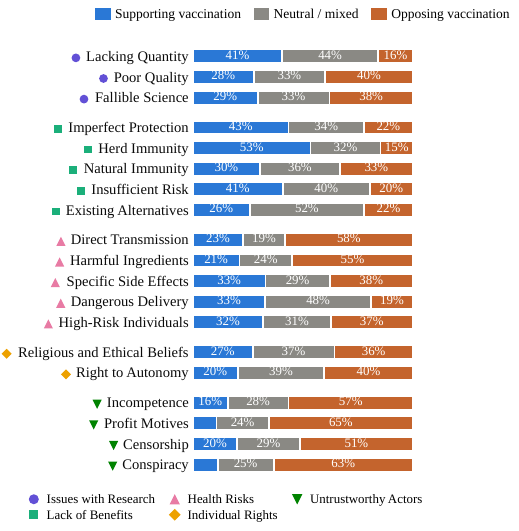}
\caption{Stance of pages labeled with each VaxConcerns category, grouped by family.}
\label{fig:category-stance-full}
\end{minipage}
\end{figure}

\autoref{tab:taxonomy} lists the five concern families and 19 categories defined in VaxConcerns taxonomy~\cite{stureborg2024vaxconcerns}.
Our paper focuses on the findings at the concern family level. \autoref{fig:category-shift} shows the breakdown of secondary categories in terms of growth during the pandemic.
We see Right to Autonomy, a category of the Individual Rights family, rising the fastest. While Existing Alternatives, Poor Quality, and Harmful Ingredients rise the slowest, as these are well represented concerns before the pandemic.

\section{Human Evaluation Details}
\label{app:audit}

We describe the human evaluation results in the main paper. Here, we additionally provide the same measurements on each of the two annotators' results (\autoref{tab:human-audit-annotators}).
The two annotators largely agree with each other.
One major issue of the LLM stance classifier is labeling pages that humans find neutral as positives. We go through these examples and find the models often over-infer, treating factual reporting on vaccines, especially positive progress, as support.

\begin{table}[h]
\centering
\small
\setlength{\tabcolsep}{4pt}
\begin{tabular}{@{}lcc@{}}
\toprule
Metric & Ann.~1 & Ann.~2 \\
\midrule
Stance accuracy & 73.3 & 75.6 \\
Stance macro-F1 & 72.8 & 75.2 \\
Summary error-free & 85.2 & 86.9 \\
Summary major error & 8.0 & 4.8 \\
Member matches title & 84.2 & 88.3 \\
Clusters with 5/5 match & 50.0 & 66.7 \\
Clusters with $\geq$4/5 match & 83.3 & 87.5 \\
\bottomrule
\end{tabular}
\caption{Per-annotator results of the human audit (\%). The results exclude cannot judge summaries (2 and 6 of 90) for reasons such as garbled source text.}
\label{tab:human-audit-annotators}
\end{table}

\begin{table*}[!t]
\centering
\scriptsize
\setlength{\tabcolsep}{4pt}
\begin{tabular}{@{}l p{0.82\textwidth}@{}}
\toprule
Category & Definition \\
\midrule
\multicolumn{2}{@{}l}{\textbf{Issues with Research}} \\
\quad Lacking Quantity & Argues that there is not enough research to answer a specific question or concern regarding vaccines. In this view, the implied solution is to conduct more scientific experiments. \\
\quad Poor Quality & Attacks elements of some existing piece of vaccine research to invalidate it or cast doubts on its results. The implied solution is to redo the experiment or analysis to fix the issues of quality. \\
\quad Fallible Science & Raises doubt in knowledge regarding vaccines based on the fact that you can never be 100\% sure of research conclusions. This view implies that more or better experiments will not solve the issue. \\
\midrule
\multicolumn{2}{@{}l}{\textbf{Lack of Benefits}} \\
\quad Imperfect Protection & Argues that efficacy, the rate of successful protection against disease, is low or imperfect. You may still get the disease even if you are vaccinated. \\
\quad Herd Immunity & Argues that you may already receive protection from disease on the basis that others around you are immune, whether naturally or through a vaccine. \\
\quad Natural Immunity & Argues that immunity that comes naturally from contracting the virus or disease is preferable or comparable to the immunity from vaccines. \\
\quad Insufficient Risk & Claims that the virus or disease which vaccines aim to prevent is not common or not dangerous. Equivalently, this can be stated as ``risks are exaggerated''. \\
\quad Existing Alternatives & Any claims that some medical alternative (whether accepted by the medical community or not) could replace vaccination. The potential alternatives can be varied, anything from preventions like ``hand washing'' to cures like ``herbal medicine'' or ``respirators''. \\
\midrule
\multicolumn{2}{@{}l}{\textbf{Health Risks}} \\
\quad Direct Transmission & Concerns of contracting or spreading virus/disease through vaccination originally meant to protect against the disease. \\
\quad Harmful Ingredients & Attributes the cause of health risks to some ingredient(s) included in vaccines that are potentially hazardous. \\
\quad Specific Side Effects & Cites specific undesirable outcomes which may occur from vaccination. \\
\quad Dangerous Delivery & Attributes the cause of health risks to the practices of vaccine delivery or circumstances around the vaccination rather than the vaccine contents. \\
\quad High-Risk Individuals & Attributes the cause of health risks to be due to some people's individualized reactions to vaccines. This claim states that some people of certain demographics or health conditions may be at higher risk than others. \\
\midrule
\multicolumn{2}{@{}l}{\textbf{Individual Rights}} \\
\quad Religious and Ethical Beliefs & Points out conflicting views between religion/moral beliefs and vaccination, arguing that such religious/moral beliefs are incompatible with getting vaccinated. \\
\quad Right to Autonomy & Argues that not getting vaccinated is your human right. This argument views vaccine mandates as a form of infringement on rights but may stretch to state that \emph{any} consequence imposed for not getting vaccinated interferes with the right to choose. \\
\midrule
\multicolumn{2}{@{}l}{\textbf{Untrustworthy Actors}} \\
\quad Incompetence & Claims that some persons or organizations involved in vaccination cannot be trusted due to their incompetence. If trusted, there may be negative consequences due to errors, mistakes, stupidity, etc. \\
\quad Profit Motives & Claims that profit motives involved in vaccination create bad incentives for decision makers. Money has to be identified as the perverse motive behind decisions. \\
\quad Censorship & Claims that anti-vax people, ideas, or data is being actively silenced or hidden by people in power. \\
\quad Conspiracy & Claims of secret plans or activities organized by people in power, either to use vaccination for some hidden purpose or to influence/change something about vaccinations. \\
\bottomrule
\end{tabular}
\caption{The VaxConcerns taxonomy~\citep{stureborg2024vaxconcerns}: five concern families (bold) and their 19 categories. Definitions are quoted from the taxonomy, and the classifier receives them verbatim in its prompt.}
\label{tab:taxonomy}
\end{table*}

\begin{figure*}[h]
\centering
\includegraphics[width=\textwidth]{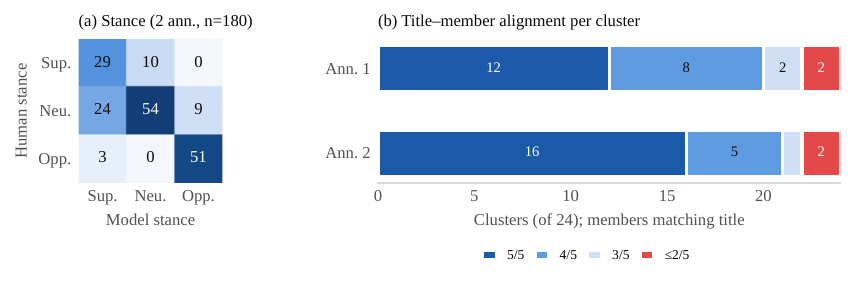}
\caption{Human evaluation on LLM-generated stance and cluster title quality. (a) Stance confusion matrix pooled over two independent annotators (rows: human label; columns: model label). (b) Number of the 24 sampled clusters by how many of five randomly sampled members match the generated cluster title.}
\label{fig:human-audit}
\end{figure*}

\end{document}